\documentclass[10pt,twocolumn,letterpaper]{article}
\usepackage[letterpaper,margin=0.75in,columnsep=0.25in]{geometry}
\usepackage[T1]{fontenc}
\usepackage{lmodern}
\usepackage{microtype}
\usepackage{amsmath,amssymb,booktabs,graphicx,multirow}
\usepackage{caption,needspace}
\usepackage{cuted,placeins}
\usepackage[numbers,sort&compress]{natbib}
\usepackage{xcolor}
\definecolor{linkblue}{rgb}{0.15,0.30,0.55}
\usepackage[colorlinks,allcolors=linkblue]{hyperref}

\newcommand{\rmvlaappref}[1]{Appendix~\ref{#1}}
\newcommand{\rmvlamainref}[2]{\ref{#1}}

\title{\texorpdfstring{$\mathrm{R}^{3}$M-WAM}{R3M-WAM}: Rethinking End-to-End Memory Supervision for History-Dependent Robotic Manipulation}
\author{}
\date{}
\author{%
  Yiqi Deng\textsuperscript{1,6}\thanks{Work done during internship at QYRO.},
  Jiafeng Xu\textsuperscript{2},
  Haoming Xu\textsuperscript{3,6,*},
  Xiaowen Chang\textsuperscript{3,6,*},\\
  Xiurui Guo\textsuperscript{4,6,*},
  Yaqing Xu\textsuperscript{5,6,*},
  Hao Dong\textsuperscript{2}\\[4pt]
  \small \textsuperscript{1}Beihang University \quad
  \textsuperscript{2}Peking University \quad
  \textsuperscript{3}University of the Chinese Academy of Sciences\\
  \small \textsuperscript{4}Beijing Institute of Technology \quad
  \textsuperscript{5}Renmin University of China \quad
  \textsuperscript{6}QYRO
}

\newcommand{\RMBenchJointSummary}{The shared checkpoint achieves 61.1\% mean success.}

\begin{document}
\maketitle
\begin{strip}
    \centering
    \includegraphics[width=\textwidth]{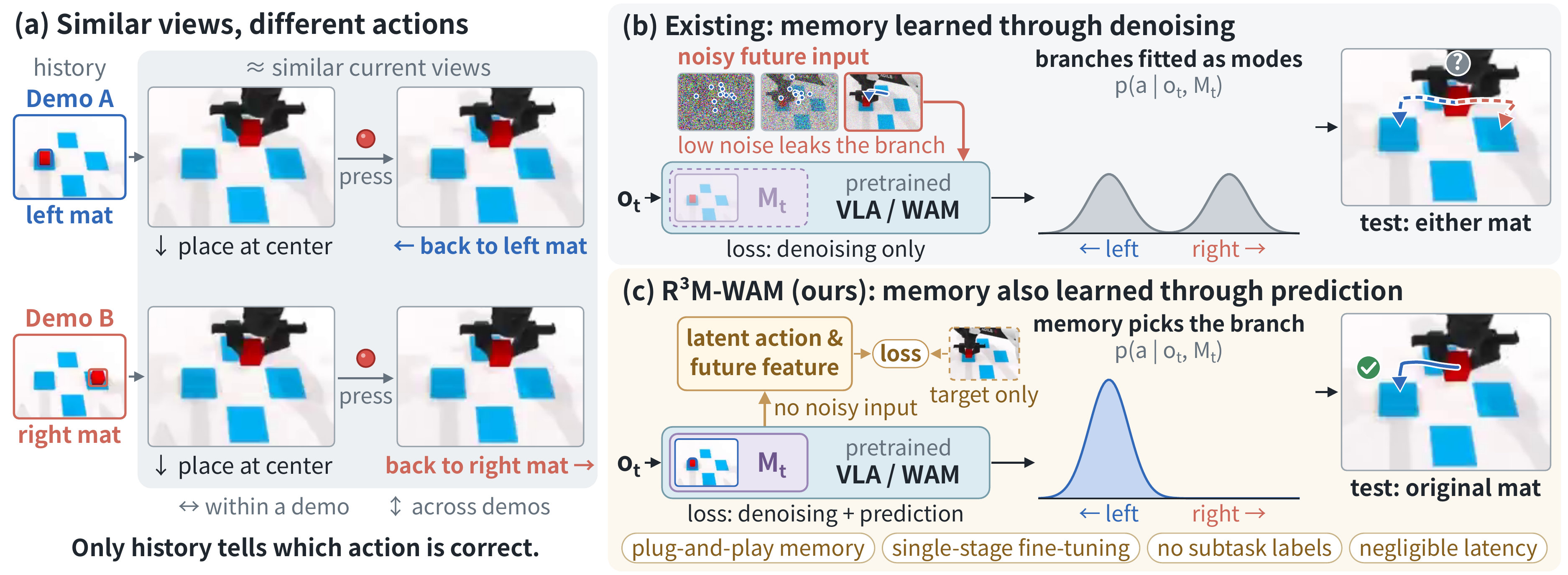}
    \captionsetup{hypcap=false}
    \captionof{figure}{\textbf{$\mathrm{R}^{3}$M-WAM overview.}
    (a) Similar current observations can require different actions depending on interaction history.
    (b) Denoising-supervised memory adaptation may fit aggregate action modes or exploit target-correlated inputs without reliably resolving historical ambiguity.
    (c) $\mathrm{R}^{3}$M-WAM complements action denoising with latent-action and future-feature prediction from current observations and memory; future observations serve only to construct supervision targets.
    The distributions and action outcomes illustrate the motivating hypothesis and intended behavior, rather than measured policy outputs.}
    \label{fig:rmvla_teaser}
    \captionsetup{hypcap=true}
\end{strip}

\begin{abstract}
Robotic manipulation is inherently partially observable: similar observations may require different actions depending on interaction history.
Many existing vision-language-action (VLA) and world-action model (WAM) policies learn action generation primarily through action-denoising objectives (e.g., diffusion or flow matching), and memory-augmented extensions often inherit these objectives when fine-tuned end-to-end.
However, policies trained with these objectives may fit the aggregate action distribution associated with similar observations without adequately resolving history-dependent action choices.
This suggests a potential supervision mismatch: action denoising alone may provide an insufficient training signal for learning to extract, retain, and utilize decision-relevant memory.
We present $\mathrm{R}^{3}$M-WAM (Rethinking Recurrent and Real-Time Memory), a lightweight memory-adaptation framework that strengthens memory learning in pretrained VLA and WAM policies through non-denoising auxiliary supervision, instantiated in this work as latent-action prediction and future-feature prediction.
Its fixed-size recurrent state aggregates interaction history through online updates at action-chunk boundaries.
The auxiliary branches predict these targets from current observations and accumulated memory.
Designed for plug-and-play integration with large-scale pretrained VLA and WAM policies, $\mathrm{R}^{3}$M-WAM integrates memory learning into a single stage of downstream post-training or task-specific fine-tuning.
Experiments in simulation and on real robots demonstrate strong performance in memory-dependent decision-making and robotic manipulation.
\end{abstract}

\section{Introduction}
\label{sec:intro}

Large-scale pretrained manipulation models provide a promising foundation for adapting robots to new tasks~\cite{intelligence2025pi05,wang2026openwam,chen2026lawam}.
Current observations, however, may not reveal what has already occurred.
Consider a household cooking scenario in which a robot is instructed to add three spoonfuls of salt to a pot.
Once the salt dissolves, the pot may look similar after one or three additions, although the robot should continue in the former case and stop in the latter.
The correct action therefore depends on interaction history.
A memory-aware policy must extract relevant evidence from observations, update and retain it over time, and use it to guide actions.
Architectural pathways for storing and accessing history enable these operations, but do not guarantee that training will teach the policy to preserve and use decision-relevant evidence.
This distinction motivates examining how memory is supervised.

Many manipulation policies based on diffusion or flow matching learn action generation primarily through action-denoising objectives~\cite{chi2025diffusion,black2024pi0,wang2026openwam}.
Memory-augmented adaptations of pretrained policies often retain this supervision to learn history-conditioned behavior~\cite{liu2026t,hamlet2025}.
However, learning to generate valid actions is not the same as learning to use history to select the appropriate action.
Two related mechanisms motivate closer examination of this supervision.
First, generative policies can model multimodal action distributions~\cite{chi2025diffusion,lipman2022flow}, including multiple valid execution strategies for the same task state.
When similar observations occur under different interaction histories, a policy that does not effectively use memory may still reduce its generative loss by fitting the aggregate action distribution across those histories, without reliably selecting the action appropriate for the current history.
Second, during denoising training, the policy's action expert is conditioned on observations and memory, and additionally receives a noise-corrupted version of the demonstrated future action trajectory.
At low sampled noise levels, this target-derived input remains close to the demonstrated trajectory and may retain cues about the demonstrated choice of action.
This poses a potential causal leakage risk for memory learning: information about the demonstrated future action choice enters through the denoising input rather than being inferred from the available history.
The expert may then reduce denoising error by refining the supplied trajectory, rather than by using memory to infer the history-dependent action choice.
Together, these considerations suggest a potential supervision mismatch: an objective that effectively trains action generation may provide insufficient incentive for learning to extract, retain, and use decision-relevant memory.
The issue is not the expressiveness of conditional generative modeling, but whether the inherited objective adequately encourages memory-dependent decisions.
This motivates task-relevant, non-denoising auxiliary supervision on branches conditioned only on information available at decision time.

We present $\mathrm{R}^{3}$M-WAM, a lightweight memory-adaptation framework designed to extend the memory capabilities of large-scale pretrained vision-language-action (VLA) and world-action model (WAM) policies during downstream adaptation.
Rather than redesigning the action-generation objective, $\mathrm{R}^{3}$M-WAM strengthens memory learning with task-relevant, non-denoising auxiliary supervision while retaining the policy's existing action loss.
In our implementation, latent-action prediction and future-feature prediction instantiate this principle: latent actions provide a compact representation shared by the policy and its predictive model, while future features encode anticipated scene states.
Both predictive branches use current observations and accumulated memory, without noise-corrupted target inputs.
The framework reuses pretrained manipulation knowledge and representation interfaces to support tasks that require information beyond the current observation.
Its efficient training recipe uses standard observation--action trajectories without additional task-phase segmentation or subtask annotations, integrating memory learning into a single stage of downstream post-training or task-specific fine-tuning.
We instantiate $\mathrm{R}^{3}$M-WAM on LaWAM, whose native latent-action and future-feature objectives provide convenient interfaces for memory adaptation~\cite{chen2026lawam}.
Figure~\ref{fig:rmvla_teaser} summarizes the history-dependent decision problem and our memory-supervision principle.

We evaluate $\mathrm{R}^{3}$M-WAM on RMBench~\cite{chen2026rmbench} and on real robots.
RMBench comprises nine simulated manipulation tasks spanning different levels of memory complexity.
The adapted policies demonstrate strong performance in history-dependent decision-making, supporting the practical value of non-denoising supervision for memory learning.
These results show that downstream memory adaptation can extend the use of pretrained manipulation capabilities to tasks in which similar current observations require different actions depending on past interactions.
Our contributions are summarized as follows:
\begin{itemize}
    \item We analyze potential limitations of inherited action-denoising supervision for memory learning, examining multimodal distribution fitting and possible target-correlated training shortcuts.
    \item We introduce lightweight memory adaptation that adds non-denoising auxiliary supervision while retaining the pretrained action-generation objective, extending pretrained manipulation capabilities to history-dependent tasks.
    \item We develop an efficient parallel training implementation for recurrent memory, integrating memory learning into a single downstream fine-tuning stage using standard observation--action trajectories without additional task-phase segmentation or subtask annotations, and demonstrate its effectiveness on RMBench and on real robots.
\end{itemize}

\section{Related work}
\label{sec:related}

\subsection{Vision-language-action and world-action models}

Recent vision-language-action (VLA) policies combine pretrained vision-language representations with generative action experts for continuous robotic control~\cite{black2024pi0,intelligence2025pi05,groot2025}, while modular frameworks support diverse backbones and action-decoding paradigms~\cite{starvla2026}.
World-action models (WAMs) couple visual dynamics with control by modeling future observations.
Some jointly generate future observations and actions during deployment~\cite{wang2026openwam,lingbotva2026,dreamzero2026}, whereas others leverage predictive representations for action generation without requiring full future-video decoding~\cite{yang2026memorywam,diT4diT2026}.
In either case, modeling future observations does not by itself ensure that a policy retains and uses decision-relevant evidence from past interactions, motivating memory-aware extensions.

\subsection{Predictive representations and latent actions}

Representation-based world models predict visual features rather than reconstruct pixels.
DINO-WM forecasts frozen DINOv2 patch features conditioned on actions~\cite{zhou2024dinowm}; V-JEPA~2 learns JEPA representations from action-free video before action-conditioned post-training~\cite{assran2025vjepa2}; LeWorldModel learns its encoder and predictor end-to-end from pixels~\cite{maes2026leworldmodel}.
Generative alternatives include DreamDojo's latent-action-conditioned video simulator and Cosmos~3's omnimodal modeling of language, images, video, audio, and actions~\cite{gao2026dreamdojo,nvidia2026cosmos3}.
Latent-action pretraining uses videos without robot action labels and can be combined with labeled trajectories for downstream control.
Prior work studies continuous codes for world modeling and planning~\cite{garrido2026latentworld}, task-centric codes for cross-embodiment transfer~\cite{bu2025univla}, and combined implicit latent-action and explicit physical-action alignment~\cite{joyai2026ra05}.
LaWAM uses a latent-action decoder to expose predicted future features to an action expert~\cite{chen2026lawam}.
We inherit this latent-action/future-feature interface to supervise history-conditioned memory learning, rather than introducing new predictive representations or latent-action formulations.

\subsection{Memory for history-aware manipulation}

MemoryVLA retains perceptual and cognitive representations of previous observations and retrieves relevant entries for action generation~\cite{memoryvla2025}.
DiM-WAM selects historical events through novelty-aware retention and redundancy consolidation, supplementing video/action denoising with progress classification and diversity regularization~\cite{dimwam2026}.
MEM separates short-term observation memory from long-term language memory, while MaP-WAM combines memory-grounded planning with low-level execution~\cite{torne2026mem,zhao2026memory}.
These hierarchical systems coordinate their levels through subtask, summary, or segment-level supervision.

Other approaches integrate history processing directly into the action policy, learning history-conditioned behavior without a separate high-level planner.
SimpleMemVLA uses sampled native-video frames, LingBot-VA maintains causal video--action caches, and MemoryWAM compresses historical context~\cite{yin2026simplememvla,lingbotva2026,yang2026memorywam}.
ReMem-VLA uses dual-level recurrent queries with past-image reconstruction~\cite{li2026remem}.
T$^{2}$Mem implements recurrent state through associative test-time updates: its inner observation-association objective governs online state updates, while its outer action flow-matching objective trains the slow memory and policy parameters~\cite{liu2026t}.
RM-WAM combines short-term visual-state and latent event memories with counterfactual utility supervision, utility-aware gating, and future-transition supervision~\cite{miao2026rmwam}.
These policy-integrated approaches retain denoising-based action-generation supervision, and several additionally use representation, memory-update, or utility objectives.
We examine whether inherited action-denoising supervision is sufficient to learn decision-relevant memory during downstream policy adaptation.
We strengthen this adaptation through task-relevant non-denoising auxiliary objectives, instantiated as latent-action and future-feature prediction from current observations and accumulated memory.

\section{Method}
\label{sec:method}

\begin{figure*}[t]
    \centering
    \includegraphics[width=\textwidth]{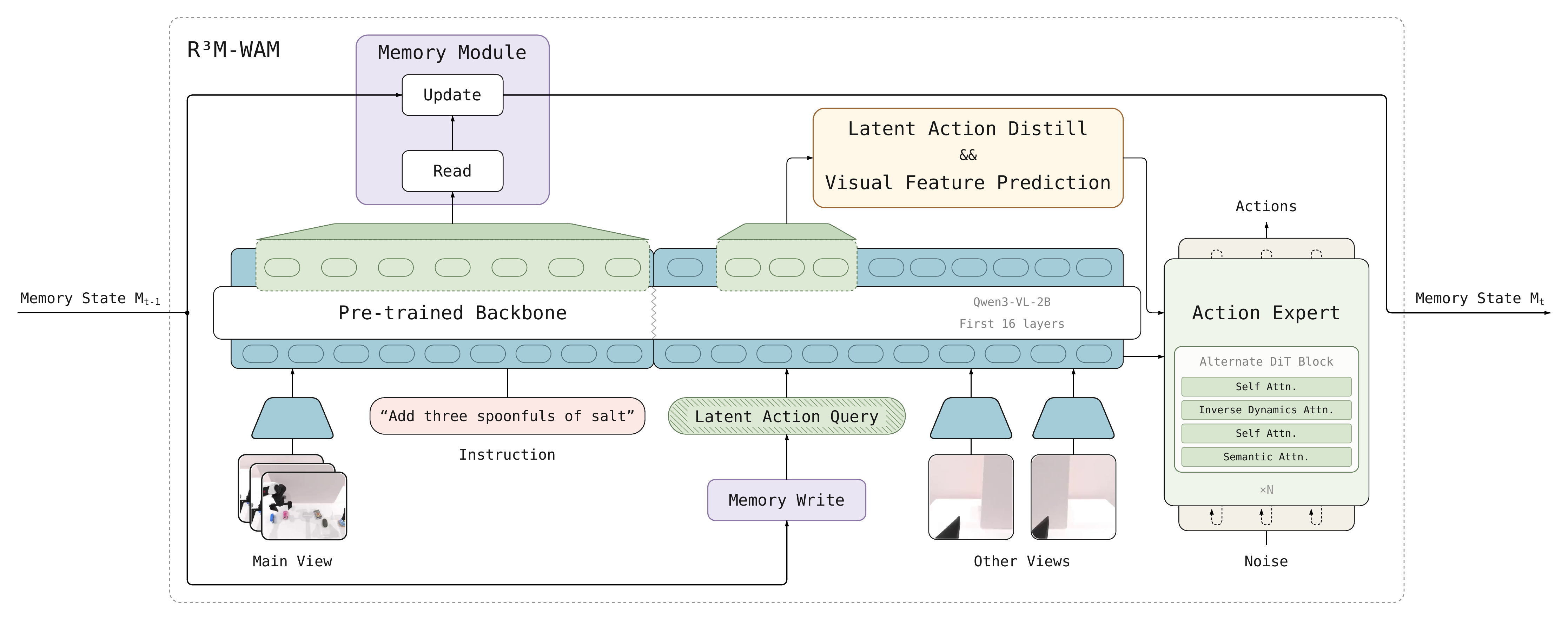}
    \caption{$\mathrm{R}^{3}$M-WAM's memory-adapted policy.
    A readout of the previous state $m_{t-1}$ supplies a residual to the native latent-action queries.
    A learned reader pools the final-layer prefix states, which encode the instruction and temporally enriched primary-view observation, to update the state to $m_t$ for the next decision.
    The memory-conditioned predictions receive latent-action and future-feature supervision alongside the inherited action objective.
    The visual observations and instruction are schematic examples of the policy inputs.}
    \label{fig:rmvla_overview}
\end{figure*}

$\mathrm{R}^{3}$M-WAM equips a pretrained manipulation policy with persistent memory during downstream fine-tuning while preserving its action-generation mechanism.
At decision step $t$ (the start of an action chunk), the policy receives a language instruction $\ell$ and the current multi-view observation $o_t$, maintains a recurrent state $m_{t-1}$, and predicts a chunk of $H$ continuous actions.
It combines fine-grained visual history with cross-chunk recurrent memory: the visual encoder incorporates recent frame-level dynamics, while the recurrent state aggregates information across action chunks.
Task-relevant non-denoising supervision trains the resulting history-conditioned predictions.
We instantiate the framework on LaWAM~\cite{chen2026lawam}, reusing its latent-action and future-feature interfaces; backbone-specific architecture details are provided in \rmvlaappref{app:method_details}.
Figure~\ref{fig:rmvla_overview} summarizes the information flow.

\subsection{Memory-adapted policy architecture}
\label{sec:memory_architecture}

\textbf{Policy interface and memory injection point.}
The causal backbone places the primary-view observation and instruction before a set of native latent-action queries $Q\in\mathbb{R}^{J\times D}$; auxiliary views and policy-conditioning tokens follow these queries.
Following the pretrained backbone implementation, $Q$ consists of $J=8$ learnable tokens, each with the backbone hidden dimension $D$.
The query output states are mapped to a compact latent action by the pretrained policy's prediction head.

We inject memory only through residuals added to the native latent-action query embeddings; the adapter preserves the existing token layout and the architectures of the retained language backbone and prediction heads.
The memory-conditioned queries therefore influence two paths: the backbone conditioning states, through causal suffix attention, and the predicted future features, through latent-action decoding.
The memory branch adds no backbone tokens and maintains a fixed-size recurrent state.

The action expert conditions on backbone hidden states together with current and predicted future visual features, both in the feature space of a frozen DINOv3 encoder~\cite{simeoni2025dinov3} that is distinct from the backbone's vision encoder used for policy observations.
The current features are extracted from the primary-view image, whereas the future features are predicted by the inherited decoder from the current features and the latent action.

\textbf{Recurrent readout, state update, and query injection.}
Let $X_t\in\mathbb{R}^{N_t\times D}$ denote the final normalized hidden states of the valid tokens preceding the latent-action query block, where $N_t$ is the number of valid prefix tokens.
A learned attention-pooling query summarizes $X_t$ into a fixed-dimensional vector $r_t$.
The pooling mask includes only valid tokens preceding the latent-action query block, excluding query tokens and subsequent auxiliary-view tokens.
The reader and residual writer are shared between the GRU~\cite{chung2014empirical} and Mamba2~\cite{dao2024transformers} implementations. $S(m)$ extracts a fixed-width summary of the carried state. For GRU it is the hidden state, and for Mamba2 it is the latest output of the block. A two-layer MLP maps the preceding summary to a residual for the $J$ native queries:
\begin{equation}
\begin{aligned}
    r_t &= R_\psi(X_t), \\
    \widetilde{Q}_t &= Q + \operatorname{reshape}\!\left(
        W_2\sigma(W_1S(m_{t-1}))\right), \\
    m_t &= G_\omega(r_t,m_{t-1}).
\end{aligned}
\label{eq:memory_update}
\end{equation}
Here $\sigma$ is SiLU, and the residual has shape $J\times D$.
The previous state conditions the current queries, and the updated state $m_t$ is used at the next decision.
Current observations condition the current prediction through the backbone's direct pathway.
We reset memory at episode boundaries and update it at action-chunk boundaries. GRU starts from a learned hidden state, while Mamba2 starts from zero convolution and state-space caches with a learned initial readout (\rmvlaappref{app:core_selection}).
The memory-conditioned policy representations for each chunk remain fixed throughout action denoising.

We initialize only the MLP's output matrix $W_2$ to zero.
This makes the memory residual initially zero for any state, preserving the native query embeddings while the memory branch is introduced.

\textbf{Fine-grained visual history.}
Chunk-level recurrent updates can underrepresent visual changes within the action-execution interval.
Following multi-frame visual encoding in MEM~\cite{torne2026mem}, we augment the backbone vision encoder for the primary view with causal temporal attention, while retaining current-frame encoding for auxiliary views.
We sample primary-view frames at stride four. The task-specific configurations use eight frames, and the mixed-task configuration uses five, including the current frame in each case.
Frame offsets are expressed in observation-sampling intervals, corresponding to the dataset recording cadence during training and the temporally aligned observation-sampling cadence during deployment.
This sampling provides temporal detail at a finer granularity than the recurrent update interval.
Factorized temporal and spatial attention reuse the pretrained vision projections.
Only the temporally enriched current-frame representations are passed to the language backbone, preserving its image-token count.
Unavailable history at episode onset is masked.

Causal temporal attention incorporates recent-frame information into the current-frame tokens; the resulting prefix states provide local temporal context for action prediction and frame-level context for chunk-level memory updates, and the recurrent state aggregates this temporally enriched information across action chunks.

\subsection{Non-denoising supervision for memory learning}
\label{sec:memory_supervision}

We retain the pretrained policy's action-denoising objective and supervise memory learning through complementary latent-action and future-feature prediction objectives:
\begin{equation}
    \mathcal{L} = \mathcal{L}_{\mathrm{act}}
    + \lambda_z\mathcal{L}_{z}
    + \lambda_v\mathcal{L}_{v}.
\label{eq:memory_objective}
\end{equation}
We reuse LaWAM's pretrained latent-action teacher and future-feature decoder to supervise memory-conditioned transition predictions while retaining the pretrained policy's action-sampling formulation.

Let $v_t$ and $v_t^{+}$ denote frozen DINOv3 features of the current primary-view image and a demonstrated future image, respectively.
In our implementation, the future target is taken from the end of the action chunk (offset $H-1$) when available.
The frozen latent-action teacher infers a target $z_t^{*}$ from the observed transition $(v_t,v_t^{+})$.
The policy predicts $\widehat{z}_t$ from the memory-conditioned query states and decodes the corresponding future features:
\begin{equation}
\begin{aligned}
    \widehat{z}_t &= g_\theta(C_t^{Q}), \\
    \widehat{v}_t^{+} &= d_\chi(v_t,\widehat{z}_t), \\
    \mathcal{L}_z &= \mathbb{E}\!\left[
        \operatorname{MSE}(\widehat{z}_t,\operatorname{sg}(z_t^{*}))\right], \\
    \mathcal{L}_v &= \mathbb{E}\!\left[
        \operatorname{MSE}(\widehat{v}_t^{+},\operatorname{sg}(v_t^{+}))\right].
\end{aligned}
\label{eq:predictive_supervision}
\end{equation}
Here $C_t^{Q}\in\mathbb{R}^{J\times D}$ contains the final normalized hidden states at the latent-action query positions, and $\operatorname{sg}$ denotes stop-gradient.
Each mean-squared error is averaged over valid target coordinates.
The latent action supplies a compact transition representation shared with the predictive decoder, while the future features describe anticipated scene changes.
The decoder therefore predicts $\widehat{v}_t^{+}$ in the same DINOv3 feature space used by the action expert.

Both predictions condition on observations available at the current decision and accumulated memory.
Future observations are used only to construct supervision targets; neither auxiliary branch takes a noise-corrupted future target as a prediction input.
Consequently, the auxiliary objectives provide history-conditioned training signals for extracting and retaining information useful for predicting the next transition.
For the joint-training recipe, only $\mathcal{L}_z$ and $\mathcal{L}_v$ update the memory parameters (reader, core, and writer). Other trainable parameters receive their gradients from the full objective in Eq.~\eqref{eq:memory_objective}, including the inherited action loss.

\subsection{Episode-sequence fine-tuning without extra annotations}
\label{sec:episode_training}

We train on temporally ordered observation--action trajectories with episode boundaries, without additional subtask, summary, or task-segment labels.
For each episode, we sample an initial phase $s$ from the default phase set $\{0,\ldots,H-1\}$ and construct decision anchors and contiguous action targets as
\begin{equation}
\begin{aligned}
    n_t &= s+tH, \\
    A_t &= (a_{n_t},\ldots,a_{n_t+H-1}).
\end{aligned}
\label{eq:episode_anchors}
\end{equation}
Anchors are generated within the episode; targets that extend beyond its end are padded and masked.
Across all $H$ phases in the default sampling scheme, every valid observation can serve as a decision anchor, avoiding a single fixed alignment for each episode.
The actions themselves are not temporally subsampled within a chunk.
For datasets in which a large phase shift could omit decisive early interactions, the phase range can be restricted independently of $H$, trading anchor coverage for preservation of early evidence.
Sampling boundaries and valid-target construction are detailed in \rmvlaappref{app:sequence_construction}.

At episode onset, unavailable visual history is masked; at the end, padded action steps and dimensions do not contribute to the action objective.
Auxiliary objectives use valid observed future targets, with incomplete tail targets masked by default.
The recurrent state remains continuous throughout the sampled sequence and is reset between episodes.
We jointly optimize the trainable policy and memory components with Eq.~\eqref{eq:memory_objective} in a single downstream fine-tuning stage, without alternating memory-only and policy-only optimization.
The predictive targets are obtained from the same trajectories and pretrained teacher, so no manual memory-content or subtask annotations are introduced.

\subsection{Causal temporal parallelization}
\label{sec:temporal_parallelization}

Naively unrolling the complete backbone once per decision leaves the expensive model computations on a sequential training path.
Our implementation instead separates a memory-independent prefix from a memory-conditioned suffix at the start of the latent-action query block.
Causal attention prevents prefix states from depending on later query embeddings; in addition, our reader is state-independent and memory is injected only into the suffix.
These conditions allow the following three-stage computation on each training rank.

\textbf{Parallel prefixes and readouts.}
We batch the visual encoding and the primary-view/instruction prefixes across decision steps, preserving each sample's masks and positions.
Learned attention pooling is also batched over time.
Per-layer prefix keys and values are retained for the corresponding suffix computation.

\textbf{Causal state updates.}
GRU unrolls over the reader outputs, and Mamba2 uses a causal convolution and a chunked state-space scan. The writer projects the preceding readouts in parallel to produce memory-conditioned query embeddings.

\textbf{Parallel suffixes and prediction heads.}
The same backbone layers process the query and auxiliary-view suffixes in parallel across decision steps, attending to each sample's own prefix keys and values.
Latent-action prediction, future-feature prediction, and action-denoising computations are then batched across decisions.
This is a partition of the token sequence, not a partition into different backbone layers or attention across different decision steps.
With matched stochastic inputs, such as dropout masks and sampled noise, it preserves the serial information flow and gradients up to numerical differences.

Backpropagation through time (BPTT) is performed within a finite window of action chunks.
For episodes longer than the configured BPTT window, state values are carried forward but detached at window boundaries.
Activation checkpointing in the visual encoder and backbone reduces saved activations without changing this recurrence.
Reader-to-backbone gradient routing is a separate implementation choice, detailed in \rmvlaappref{app:parallel_training}.
This decomposition parallelizes the expensive encoders and prediction heads while preserving the causal state dependencies and within-window temporal gradients.

\subsection{Length-bucketed multi-task training}
\label{sec:length_buckets}

A training candidate is an episode paired with a valid starting phase. Its cost proxy is the number of action chunks, $\lceil(L-s)/H\rceil$, for episode length $L$ and phase $s$. We shuffle ties, sort candidates by this length, and split the sorted list into $K$ equal-capacity buckets. Each bucket is shuffled independently at the start of a pass over the data.

Each microbatch draws candidates from one bucket and assigns one sequence to each training rank. Grouping sequences of similar length reduces variation in work across ranks and is intended to reduce synchronization stalls. We set the number of accumulation steps to $K$ and visit each bucket once per optimizer update. Sampling without replacement within each bucket gives uniform coverage of the eligible episode--phase pairs over a full pass. Each loss term is normalized by its total valid supervision count across the accumulated sequences and ranks.

\section{Experiments}
\label{sec:experiments}

We evaluate $\mathrm{R}^{3}$M-WAM on memory-dependent simulated manipulation and real-world tissue extraction, examining task performance, the supervision of the memory branch, and the complementary roles of fine-grained visual history and cross-chunk recurrence.

\subsection{Experimental setup}
\label{sec:experimental_setup}

\textbf{Benchmark and evaluation protocol.}
RMBench~\cite{chen2026rmbench} comprises nine dual-arm manipulation tasks in which the current observation may be insufficient to determine the appropriate action.
Five tasks require retaining episode-initial evidence (object position or configuration), and four require accumulating interaction history (previous trials or completed button presses), corresponding to the benchmark's task memory complexity (TMC) categories $M(1)$ and $M(n)$, respectively.
We use the publicly released 50 expert demonstrations per task and evaluate our checkpoints over 100 rollouts per task on a fixed, task-specific manifest of environment seeds and instructions.
We report task success rates and their unweighted mean over all nine tasks; scores quoted from the RMBench paper retain their original evaluation protocol and are marked separately.

\textbf{Training and deployment.}
We fine-tune a separate GRU policy per task and jointly fine-tune a shared Mamba2 policy on all nine tasks. Both recipes use AdamW with cosine learning-rate decay.
Settings are summarized in Table~\ref{tab:experiment_settings}, with further details in \rmvlaappref{app:experiment_details}.
Initial and subsequent evidence share the same reader and recurrent state, without a dedicated initial-frame pathway.
At deployment, the policy executes a full action chunk before the next inference and memory update. Task-specific policies use 20 or 32 actions per chunk, depending on the task, and the joint policy uses 20.

\begin{table}[t]
    \caption{RMBench training and deployment settings. Sequence batches count sampled episode--phase pairs.}
    \label{tab:experiment_settings}
    \centering
    \small
    \setlength{\tabcolsep}{3pt}
    \begin{tabular}{@{}lcc@{}}
        \toprule
        Setting & Task-specific & Joint \\
        \midrule
        Recurrent core & GRU & Mamba2 \\
        Training hardware & $8\times$ A100 & $8\times$ A100 \\
        Optimizer updates per run & 20,000 & 10,000 \\
        Global sequence batch & 8 & 72 \\
        Policy and memory peak LR & $10^{-4}$ & $10^{-4}$ \\
        Future decoder peak LR & $3\times10^{-4}$ & $3\times10^{-4}$ \\
        Minimum base LR & $5\times10^{-7}$ & $5\times10^{-7}$ \\
        Action chunk length & 20 or 32 & 20 \\
        Primary history / stride & 8 / 4 & 5 / 4 \\
        \bottomrule
    \end{tabular}
\end{table}

\begin{table*}[!t]
    \caption{Success rates (\%) on RMBench. $\dagger$ marks literature scores, which retain their original protocols. Mem-0 uses benchmark subtask and termination annotations. The overall average weights all nine tasks equally. Bold indicates the highest score, including ties.}
    \label{tab:rmbench_results}
    \centering
    \small
    \setlength{\tabcolsep}{3pt}
    \begin{tabular}{@{}lcrrrrrrr@{}}
        \toprule
        Task & TMC & $\pi_{0.5}^{\dagger}$ & Mem-0$^{\dagger}$ & LingBot-VA$^{\dagger}$ & DiM-WAM$^{\dagger}$ & OpenWAM
        & \shortstack{Per-task GRU\\9 checkpoints}
        & \shortstack{Joint Mamba2\\1 checkpoint} \\
        \midrule
        Observe and Pick Up & $M(1)$ & 9 & 4 & 4 & 13 & \textbf{21} & 18 & 13 \\
Rearrange Blocks & $M(1)$ & 13 & 89 & 63 & 99 & 76 & \textbf{100} & 99 \\
Put Back Block & $M(1)$ & 11 & 90 & 41 & 98 & 23 & \textbf{100} & \textbf{100} \\
Swap Blocks & $M(1)$ & 24 & 67 & 38 & \textbf{96} & 12 & 94 & \textbf{96} \\
Swap T & $M(1)$ & 15 & 14 & 25 & \textbf{97} & 10 & 18 & 10 \\
Group average & $M(1)$ & 14.4 & 52.8 & 34.2 & \textbf{80.6} & 28.4 & 66.0 & 63.6 \\
\midrule
Battery Try & $M(n)$ & 16 & 28 & 33 & 48 & 52 & 95 & \textbf{97} \\
Blocks Ranking Try & $M(n)$ & 6 & 18 & 48 & \textbf{87} & 53 & 83 & 46 \\
Cover Blocks & $M(n)$ & 0 & \textbf{68} & 42 & 56 & 0 & 35 & 65 \\
Press Button & $M(n)$ & 0 & 0 & 19 & 34 & 0 & \textbf{56} & 24 \\
Group average & $M(n)$ & 5.5 & 28.5 & 35.5 & 56.3 & 26.3 & \textbf{67.3} & 58.0 \\
\midrule
Overall average & -- & 10.4 & 42.0 & 34.8 & \textbf{69.8} & 27.4 & 66.6 & 61.1 \\
\bottomrule

    \end{tabular}
\end{table*}

\Needspace{8\baselineskip}
\subsection{Comparison on RMBench}
\label{sec:rmbench_results}

We compare $\mathrm{R}^{3}$M-WAM with $\pi_{0.5}$~\cite{intelligence2025pi05}, Mem-0~\cite{chen2026rmbench}, LingBot-VA~\cite{lingbotva2026}, DiM-WAM~\cite{dimwam2026}, and OpenWAM~\cite{wang2026openwam}.
Table~\ref{tab:rmbench_results} reports group and overall means. We quote $\pi_{0.5}$ and Mem-0 from RMBench and take both LingBot-VA and DiM-WAM from Table~II of the DiM-WAM paper. Mem-0 uses benchmark-provided subtask and termination annotations. These comparisons include differences in pretraining, model architecture, and evaluation protocol.

DiM-WAM leads overall at 69.8\%. Our task-specific GRU policies achieve 66.6\% mean success, and the joint Mamba2 policy covers all nine tasks with one model. \RMBenchJointSummary{} On the $M(n)$ tasks that depend on accumulated interaction history, both R$^3$M-WAM variants score higher than DiM-WAM (67.3\% for GRU and 58.0\% for Mamba2, compared with 56.3\%). The joint policy has 2.63B parameters and predicts future visual features in a frozen feature space. DiM-WAM extends the LingBot-VA architecture, whose video stream is initialized from Wan2.2-5B~\cite{lingbotva2026}.

Table~\ref{tab:policy_efficiency} compares parameter counts and action-chunk inference latency.

\par\medskip\noindent
\begin{minipage}{\columnwidth}
    \captionsetup{type=table}
    \caption{Model size and action-chunk inference latency.}
    \label{tab:policy_efficiency}
    \centering
    \small
    \setlength{\tabcolsep}{3pt}
    \begin{tabular*}{\linewidth}{@{\extracolsep{\fill}}lcrl@{}}
        \toprule
        Method & Params. & ms/chunk & GPU \\
        \midrule
        $\mathrm{R}^{3}$M-WAM & 2.6B & \textbf{107.60} & RTX 5090 \\
        OpenWAM-$\alpha$~\cite{wang2026openwam} & 6B & $\sim$170 & RTX 5090 \\
        LingBot-VA~\cite{lingbotva2026} & \multirow{2}{*}{5.3B$^{\dagger}$} & 4,482 & A100 \\
        DiM-WAM~\cite{dimwam2026} & & --- & --- \\
        \bottomrule
    \end{tabular*}
    \par\smallskip
    {\raggedright\footnotesize
    OpenWAM-$\alpha$ reports its accelerated joint denoising loop.
    LingBot-VA uses the BF16
    LIBERO timing from LaWAM (10 denoising steps)~\cite{chen2026lawam}.
    $^{\dagger}$DiM-WAM adds historical-event memory to the 5.3B LingBot-VA model.
    Dashes indicate unreported values.\par}
\end{minipage}\par\medskip

\textbf{Training throughput with length bucketing.}
On one node with eight A100 GPUs, we compared random grouping followed by length bucketing, using the same 72 episode--phase sequences per optimizer update and the same training configuration in both runs. After four warmup updates, we timed 12 updates comprising 26,658 action chunks per run. Length bucketing increased throughput from 26.0 to 46.6 action chunks/s (+79.0\%).

\subsection{Analysis of memory learning}
\label{sec:memory_ablations}

We conduct two groups of ablations, examining supervision sources for memory learning and the contributions of fine-grained visual history and cross-chunk recurrence.

\textbf{Supervision of the memory branch.}
On Put Back Block, we vary which losses supply gradients to the reader, recurrent core, and query writer while keeping the full objective for non-memory parameters (Table~\ref{tab:memory_supervision}).
All four variants share the same demonstrations and pretrained initialization and use a separate 10,000-update protocol with episode-end-clamped future targets, whereas the main 20,000-update runs mask incomplete auxiliary targets.
Table~\ref{tab:memory_supervision} therefore uses an independently trained, protocol-matched full-supervision control rather than the main checkpoint.
Optimizer and gradient-routing details are provided in \rmvlaappref{app:training_configuration} and \rmvlaappref{app:supervision_routing}.
This comparison evaluates supervision contributions, not the proposed target-correlated shortcut mechanism.

\begin{table}[t]
    \caption{Memory-gradient supervision on Put Back Block. A checkmark indicates that the loss supplies gradients to memory parameters; non-memory parameters receive the full objective in every row. All entries use the same 10k-update, tail-supervised protocol.}
    \label{tab:memory_supervision}
    \centering
    \small
    \setlength{\tabcolsep}{3pt}
    \begin{tabular}{@{}lcccc@{}}
        \toprule
        Memory supervision & $\mathcal{L}_{\mathrm{act}}$ & $\mathcal{L}_z$ & $\mathcal{L}_v$ & \shortstack{Success\\(\%)} \\
        \midrule
        Full supervision & $\checkmark$ & $\checkmark$ & $\checkmark$ & \textbf{100} \\
        Action only & $\checkmark$ & -- & -- & 27 \\
        Predictions only & -- & $\checkmark$ & $\checkmark$ & \textbf{100} \\
        No future-feature gradient & $\checkmark$ & $\checkmark$ & -- & 64 \\
        \bottomrule
    \end{tabular}
\end{table}

Full supervision and prediction-only supervision both achieve 100\% success, compared with 27\% for action-only supervision.
Removing only the future-feature gradient yields 64\% success, 36 percentage points below full supervision.
These results support the contribution of non-denoising predictive gradients to memory learning in this configuration.
Removing action-loss gradients from memory produces no observed drop in success, but the action loss still trains non-memory parameters; the comparison does not establish that action supervision is unnecessary for the policy as a whole.

\Needspace{3\baselineskip}
\textbf{Fine-grained history and cross-chunk recurrence.}
We separate the two history components by removing recurrence while retaining visual history, and by reverting the backbone vision encoder for the primary view to single-frame processing while retaining recurrence (Table~\ref{tab:history_components}).
On Press Button, the no-history and visual-history-only variants both achieve 0\% success; recurrent memory alone achieves 20\%, and the full $\mathrm{R}^{3}$M-WAM achieves 56\%.
The full configuration exceeds recurrent memory alone by 36 percentage points.
This pattern is consistent with complementary temporal roles for frame-level context within individual presses and recurrent aggregation across action chunks.
Cross-backbone adaptation and alternating-optimization diagnostics are discussed in \rmvlaappref{app:optimization_diagnostics}.

\begin{table}[t]
    \caption{History-component controls for Press Button. Dashes in the component columns indicate absence. The full $\mathrm{R}^{3}$M-WAM score is reproduced from Table~\ref{tab:rmbench_results}.}
    \label{tab:history_components}
    \centering
    \small
    \setlength{\tabcolsep}{3pt}
    \begin{tabular}{@{}lccc@{}}
        \toprule
        Variant & \shortstack{Visual\\history} & \shortstack{Recurrent\\state} & \shortstack{Success\\(\%)} \\
        \midrule
        Neither component & -- & -- & 0 \\
        Visual history only & $\checkmark$ & -- & 0 \\
        Recurrent state only & -- & $\checkmark$ & 20 \\
        Full $\mathrm{R}^{3}$M-WAM & $\checkmark$ & $\checkmark$ & \textbf{56} \\
        \bottomrule
    \end{tabular}
\end{table}

\subsection{Real-world evaluation}
\label{sec:real_world_evaluation}

\begin{figure}[!tb]
    \centering
    \IfFileExists{fig/g2_tissue_extraction.jpg}{
        \includegraphics[width=0.88\columnwidth]{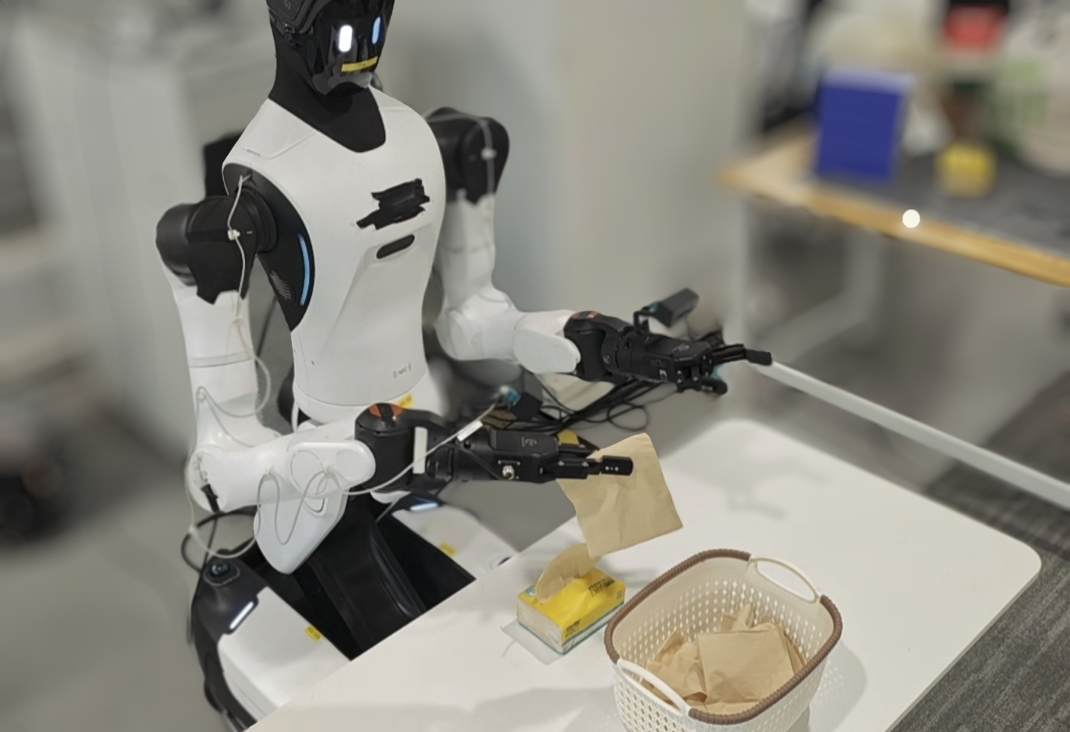}
    }{
        \fbox{\parbox[c][0.50\columnwidth][c]{0.92\columnwidth}{\centering\small AGIBot G2 tissue extraction\\[4pt]Author-supplied photograph pending local file}}
    }
    \caption{Real-world tissue-extraction task on AGIBot G2. The policy must extract the instructed number of tissues before returning to rest, using head- and wrist-camera observations.}
    \label{fig:g2_tissue_extraction}
\end{figure}

\textbf{Task and protocol.}
We evaluate tissue extraction on an AGIBot G2 robot with a head camera and two wrist cameras (Figure~\ref{fig:g2_tissue_extraction}).
The instruction specifies how many tissues to extract; after each extraction, the robot must either continue or return its arms to rest.
Repeated cycles produce similar local observations, while the correct continue-or-stop decision depends on the number of completed extractions.
Demonstrations are recorded at 30\,Hz, and deployment sends actions at the same rate, executing all 32 actions per chunk.

Both policies use the same 143 demonstrations, pretrained LaWAM weights, and 20,000 optimizer updates with identical optimizer and learning-rate settings.
The baseline is the original LaWAM without our memory components; its native sampling differs from $\mathrm{R}^{3}$M-WAM's episode-sequence sampling, so equal update counts approximately match the optimization budget but not data exposure or computation.
Each policy is evaluated over 56 trials; success requires extracting exactly the instructed number of tissues and returning to rest, while an empty grasp or termination at an incorrect count is recorded as failure.

\begin{table}[t]
    \caption{Real-world tissue extraction on AGIBot G2. Entries report successful trials / total trials and success rate. The policies share training data, pretrained initialization, and 20k optimizer updates, but use different sampling procedures.}
    \label{tab:real_world_results}
    \centering
    \small
    \begin{tabular}{@{}cc@{}}
        \toprule
        LaWAM (no memory) & $\mathrm{R}^{3}$M-WAM \\
        \midrule
        33/56 (58.9\%) & 55/56 (\textbf{98.2\%}) \\
        \bottomrule
    \end{tabular}
\end{table}

\textbf{Results and inference cost.}
$\mathrm{R}^{3}$M-WAM succeeds in 55 of 56 trials versus 33 of 56 for the no-memory baseline (98.2\% versus 58.9\%, a gain of 39.3 percentage points), supporting the practical effectiveness of history-conditioned adaptation on this progress-dependent task.
The recurrent adapter adds 75.52M parameters (reader, GRU, learned initial state, and residual writer); the temporal visual modification adds no new projection parameters.
After three warm-up calls without robot commands, we measure 500 complete policy inferences per model on an RTX 5090 with ten denoising steps.
Mean latency is 107.60\,ms for $\mathrm{R}^{3}$M-WAM versus 87.58\,ms for LaWAM, an increase of 20.02\,ms (22.9\%), including additional historical visual encoding and the recurrent adapter.
This measures model computation only, excluding camera acquisition, communication, and action execution.
Parameter accounting and timing details are provided in \rmvlaappref{app:efficiency_accounting}.

\FloatBarrier
\section{Conclusion}
\label{sec:conclusion}

We present $\mathrm{R}^{3}$M-WAM, a memory-adaptation framework that complements inherited action-denoising supervision with task-relevant, non-denoising prediction of latent actions and future features.
The predictive branches use current observations and accumulated memory, without receiving noise-corrupted future targets as inputs.
The architecture combines fine-grained visual history with a fixed-size recurrent state, while residual query injection preserves the pretrained policy's token layout and action-generation mechanism.
The framework supports joint, single-stage downstream fine-tuning on observation--action trajectories without additional subtask or memory-content annotations.
Its causal computation allows encoder and prediction processing to be parallelized while retaining sequential recurrent updates.

In real-robot evaluations, $\mathrm{R}^{3}$M-WAM substantially outperforms a baseline without memory adaptation, with both policies initialized from the same pretrained weights.
These results support the practical effectiveness of the complete adaptation for history-dependent manipulation.
More broadly, this work motivates considering how memory learning is supervised, alongside how memory is represented and accessed.
Direct investigation of potential target-correlated training shortcuts and validation across a broader range of pretrained backbones remain promising directions for future work.

\bibliographystyle{plainnat}
\bibliography{main}

\begin{thebibliography}{33}
\providecommand{\natexlab}[1]{#1}
\providecommand{\url}[1]{\texttt{#1}}
\expandafter\ifx\csname urlstyle\endcsname\relax
  \providecommand{\doi}[1]{doi: #1}\else
  \providecommand{\doi}{doi: \begingroup \urlstyle{rm}\Url}\fi

\bibitem[Assran et~al.(2025)Assran, Bardes, Fan, Garrido, Howes, Komeili,
  Muckley, Rizvi, Roberts, Sinha, Zholus, Arnaud, Gejji, Martin, Hogan, Dugas,
  Bojanowski, Khalidov, Labatut, Massa, Szafraniec, Krishnakumar, Li, Ma,
  Chandar, Meier, LeCun, Rabbat, and Ballas]{assran2025vjepa2}
Mido Assran, Adrien Bardes, David Fan, Quentin Garrido, Russell Howes, Mojtaba
  Komeili, Matthew Muckley, Ammar Rizvi, Claire Roberts, Koustuv Sinha, Artem
  Zholus, Sergio Arnaud, Abha Gejji, Ada Martin, Francois~Robert Hogan, Daniel
  Dugas, Piotr Bojanowski, Vasil Khalidov, Patrick Labatut, Francisco Massa,
  Marc Szafraniec, Kapil Krishnakumar, Yong Li, Xiaodong Ma, Sarath Chandar,
  Franziska Meier, Yann LeCun, Michael Rabbat, and Nicolas Ballas.
\newblock {V-JEPA 2: Self-Supervised Video Models Enable Understanding,
  Prediction and Planning}.
\newblock \emph{arXiv preprint arXiv:2506.09985}, 2025.
\newblock URL \url{https://arxiv.org/abs/2506.09985v1}.

\bibitem[Black et~al.(2024)Black, Brown, Driess, Esmail, Equi, Finn,
  et~al.]{black2024pi0}
Kevin Black, Noah Brown, Danny Driess, Adnan Esmail, Michael Equi, Chelsea
  Finn, et~al.
\newblock {$\pi_0$: A Vision-Language-Action Flow Model for General Robot
  Control}.
\newblock \emph{arXiv preprint arXiv:2410.24164}, 2024.
\newblock URL \url{https://arxiv.org/abs/2410.24164}.

\bibitem[Bu et~al.(2025)Bu, Yang, Cai, Gao, Ren, Yao, Luo, and
  Li]{bu2025univla}
Qingwen Bu, Yanting Yang, Jisong Cai, Shenyuan Gao, Guanghui Ren, Maoqing Yao,
  Ping Luo, and Hongyang Li.
\newblock {UniVLA: Learning to Act Anywhere with Task-centric Latent Actions}.
\newblock \emph{arXiv preprint arXiv:2505.06111}, 2025.
\newblock URL \url{https://arxiv.org/abs/2505.06111v3}.

\bibitem[Chen et~al.(2026{\natexlab{a}})Chen, Wang, Chen, Chen, Gao, Tang, Li,
  Liu, Yao, Li, Xu, and Yu]{chen2026lawam}
Jialei Chen, Kai Wang, Kang Chen, Shuaihang Chen, Feng Gao, Wenhao Tang,
  Zhiyuan Li, Weilin Liu, Zhuyu Yao, Boxun Li, Yuanbo Xu, and Chao Yu.
\newblock {LaWAM: Latent World Action Models for Efficient Dynamics-Aware Robot
  Policies}.
\newblock \emph{arXiv preprint arXiv:2606.15768}, 2026{\natexlab{a}}.
\newblock URL \url{https://arxiv.org/abs/2606.15768v2}.

\bibitem[Chen et~al.(2026{\natexlab{b}})Chen, Wang, Li, Qin, Shi, Li, Hu,
  Zhang, Wang, Chen, Wang, Wang, Yang, Xu, Wu, Mu, Yang, Dong, and
  Luo]{chen2026rmbench}
Tianxing Chen, Yuran Wang, Mingleyang Li, Yan Qin, Hao Shi, Zixuan Li, Yifan
  Hu, Yingsheng Zhang, Kaixuan Wang, Yue Chen, Hongcheng Wang, Junjie Wang,
  Tianhang Yang, Renjing Xu, Ruihai Wu, Yao Mu, Yaodong Yang, Hao Dong, and
  Ping Luo.
\newblock {RMBench: Memory-Dependent Robotic Manipulation Benchmark with
  Insights into Policy Design}.
\newblock \emph{arXiv preprint arXiv:2603.01229}, 2026{\natexlab{b}}.
\newblock URL \url{https://arxiv.org/abs/2603.01229v4}.

\bibitem[Chi et~al.(2023)Chi, Xu, Feng, Cousineau, Du, Burchfiel, Tedrake, and
  Song]{chi2025diffusion}
Cheng Chi, Zhenjia Xu, Siyuan Feng, Eric Cousineau, Yilun Du, Benjamin
  Burchfiel, Russ Tedrake, and Shuran Song.
\newblock {Diffusion Policy: Visuomotor Policy Learning via Action Diffusion}.
\newblock \emph{arXiv preprint arXiv:2303.04137}, 2023.
\newblock URL \url{https://arxiv.org/abs/2303.04137v5}.

\bibitem[Chung et~al.(2014)Chung, Gulcehre, Cho, and
  Bengio]{chung2014empirical}
Junyoung Chung, Caglar Gulcehre, KyungHyun Cho, and Yoshua Bengio.
\newblock {Empirical Evaluation of Gated Recurrent Neural Networks on Sequence
  Modeling}.
\newblock \emph{arXiv preprint arXiv:1412.3555}, 2014.
\newblock URL \url{https://arxiv.org/abs/1412.3555v1}.

\bibitem[Dao and Gu(2024)]{dao2024transformers}
Tri Dao and Albert Gu.
\newblock {Transformers are SSMs: Generalized Models and Efficient Algorithms
  Through Structured State Space Duality}.
\newblock In \emph{Proceedings of the 41st International Conference on Machine
  Learning}, volume 235 of \emph{Proceedings of Machine Learning Research},
  pages 10041--10071. PMLR, 2024.
\newblock URL \url{https://proceedings.mlr.press/v235/dao24a.html}.

\bibitem[Gao et~al.(2026)Gao, Liang, Zheng, Malik, Ye, Yu, Tseng, Dong, Mo,
  Lin, Ma, Nah, Magne, Xiang, Xie, Zheng, Niu, Tan, Zentner, Kurian, Indupuru,
  Jannaty, Gu, Zhang, Malik, Abbeel, Liu, Zhu, Jang, and Fan]{gao2026dreamdojo}
Shenyuan Gao, William Liang, Kaiyuan Zheng, Ayaan Malik, Seonghyeon Ye, Sihyun
  Yu, Wei-Cheng Tseng, Yuzhu Dong, Kaichun Mo, Chen-Hsuan Lin, Qianli Ma,
  Seungjun Nah, Loic Magne, Jiannan Xiang, Yuqi Xie, Ruijie Zheng, Dantong Niu,
  You~Liang Tan, K.~R. Zentner, George Kurian, Suneel Indupuru, Pooya Jannaty,
  Jinwei Gu, Jun Zhang, Jitendra Malik, Pieter Abbeel, Ming-Yu Liu, Yuke Zhu,
  Joel Jang, and Linxi Fan.
\newblock {DreamDojo: A Generalist Robot World Model from Large-Scale Human
  Videos}.
\newblock \emph{arXiv preprint arXiv:2602.06949}, 2026.
\newblock URL \url{https://arxiv.org/abs/2602.06949v1}.

\bibitem[Garrido et~al.(2026)Garrido, Nagarajan, Terver, Ballas, LeCun, and
  Rabbat]{garrido2026latentworld}
Quentin Garrido, Tushar Nagarajan, Basile Terver, Nicolas Ballas, Yann LeCun,
  and Michael Rabbat.
\newblock {Learning Latent Action World Models In The Wild}.
\newblock \emph{arXiv preprint arXiv:2601.05230}, 2026.
\newblock URL \url{https://arxiv.org/abs/2601.05230v2}.

\bibitem[{JoyAI-RA Team}(2026)]{joyai2026ra05}
{JoyAI-RA Team}.
\newblock {JoyAI-RA 0.5: Scaling Robot Manipulation Learning via Dual Action
  Alignment}.
\newblock \emph{arXiv preprint arXiv:2608.05674}, 2026.
\newblock URL \url{https://arxiv.org/abs/2608.05674v1}.

\bibitem[Koo et~al.(2025)Koo, Choi, Kim, Lee, Kim, Seo, and Shin]{hamlet2025}
Myungkyu Koo, Daewon Choi, Taeyoung Kim, Kyungmin Lee, Changyeon Kim, Younggyo
  Seo, and Jinwoo Shin.
\newblock {HAMLET: Switch your Vision-Language-Action Model into a
  History-Aware Policy}.
\newblock \emph{arXiv preprint arXiv:2510.00695}, 2025.
\newblock URL \url{https://arxiv.org/abs/2510.00695v3}.

\bibitem[Li et~al.(2026{\natexlab{a}})Li, Shen, Chen, Yang, Wang, Shi, Bing,
  Liu, and Knoll]{li2026remem}
Hang Li, Fengyi Shen, Dong Chen, Liudi Yang, Xudong Wang, Jinkui Shi, Zhenshan
  Bing, Ziyuan Liu, and Alois Knoll.
\newblock {ReMem-VLA: Empowering Vision-Language-Action Model with Memory via
  Dual-Level Recurrent Queries}.
\newblock \emph{arXiv preprint arXiv:2603.12942}, 2026{\natexlab{a}}.
\newblock URL \url{https://arxiv.org/abs/2603.12942v1}.

\bibitem[Li et~al.(2026{\natexlab{b}})Li, Zhang, Luo, Yang, Wang, Han, Yu, Gao,
  Xue, Zhu, Shen, and Xu]{lingbotva2026}
Lin Li, Qihang Zhang, Yiming Luo, Shuai Yang, Ruilin Wang, Fei Han, Mingrui Yu,
  Zelin Gao, Nan Xue, Xing Zhu, Yujun Shen, and Yinghao Xu.
\newblock {Causal World Modeling for Robot Control}.
\newblock \emph{arXiv preprint arXiv:2601.21998}, 2026{\natexlab{b}}.
\newblock URL \url{https://arxiv.org/abs/2601.21998v2}.

\bibitem[Lipman et~al.(2022)Lipman, Chen, Ben-Hamu, Nickel, and
  Le]{lipman2022flow}
Yaron Lipman, Ricky T.~Q. Chen, Heli Ben-Hamu, Maximilian Nickel, and Matt Le.
\newblock {Flow Matching for Generative Modeling}.
\newblock \emph{arXiv preprint arXiv:2210.02747}, 2022.
\newblock URL \url{https://arxiv.org/abs/2210.02747v2}.

\bibitem[Liu et~al.(2026)Liu, Huang, Hong, Du, Cao, Fei-Fei, and Wu]{liu2026t}
Yize Liu, Huang Huang, Yining Hong, Zijian Du, Zhi Cao, Li~Fei-Fei, and Jiajun
  Wu.
\newblock {T$^2$Mem: Learning Test-Time Memory for Robotics}.
\newblock \emph{arXiv preprint arXiv:2609.36720}, 2026.
\newblock URL \url{https://arxiv.org/abs/2609.36720v1}.

\bibitem[Ma et~al.(2026)Ma, Zheng, Wang, Jiang, Cui, Liang, and
  Yang]{diT4diT2026}
Teli Ma, Jia Zheng, Zifan Wang, Chunli Jiang, Andy Cui, Junwei Liang, and Shuo
  Yang.
\newblock {DiT4DiT: Jointly Modeling Video Dynamics and Actions for
  Generalizable Robot Control}.
\newblock \emph{arXiv preprint arXiv:2603.10448}, 2026.
\newblock URL \url{https://arxiv.org/abs/2603.10448v1}.

\bibitem[Maes et~al.(2026)Maes, Le~Lidec, Scieur, LeCun, and
  Balestriero]{maes2026leworldmodel}
Lucas Maes, Quentin Le~Lidec, Damien Scieur, Yann LeCun, and Randall
  Balestriero.
\newblock {LeWorldModel: Stable End-to-End Joint-Embedding Predictive
  Architecture from Pixels}.
\newblock \emph{arXiv preprint arXiv:2603.19312}, 2026.
\newblock URL \url{https://arxiv.org/abs/2603.19312v3}.

\bibitem[Miao et~al.(2026)Miao, Yu, Liu, Yang, Chen, Zheng, Wang, and
  Zhang]{miao2026rmwam}
Cui Miao, Junhao Yu, Ping Liu, Ning Yang, Xuhua Chen, He~Zheng, Xiaodong Wang,
  and Tao Zhang.
\newblock {RM-WAM: Reliable Memory-Augmented World Action Models for
  Long-Horizon Robot Manipulation}.
\newblock \emph{arXiv preprint arXiv:2610.15305}, 2026.
\newblock URL \url{https://arxiv.org/abs/2610.15305v2}.

\bibitem[{NVIDIA}(2025)]{groot2025}
{NVIDIA}.
\newblock {GR00T N1: An Open Foundation Model for Generalist Humanoid Robots}.
\newblock \emph{arXiv preprint arXiv:2503.14734}, 2025.
\newblock URL \url{https://arxiv.org/abs/2503.14734}.

\bibitem[{NVIDIA}(2026)]{nvidia2026cosmos3}
{NVIDIA}.
\newblock {Cosmos 3: Omnimodal World Models for Physical AI}.
\newblock \emph{arXiv preprint arXiv:2606.02800}, 2026.
\newblock URL \url{https://arxiv.org/abs/2606.02800v4}.

\bibitem[{Physical Intelligence} et~al.(2025){Physical Intelligence}, Black,
  Brown, Darpinian, Dhabalia, Driess, et~al.]{intelligence2025pi05}
{Physical Intelligence}, Kevin Black, Noah Brown, James Darpinian, Karan
  Dhabalia, Danny Driess, et~al.
\newblock {$\pi_{0.5}$: a Vision-Language-Action Model with Open-World
  Generalization}.
\newblock \emph{arXiv preprint arXiv:2504.16054}, 2025.
\newblock URL \url{https://arxiv.org/abs/2504.16054}.

\bibitem[Shi et~al.(2025)Shi, Xie, Liu, Sun, Liu, Wang, Zhou, Fan, Zhang, and
  Huang]{memoryvla2025}
Hao Shi, Bin Xie, Yingfei Liu, Lin Sun, Fengrong Liu, Tiancai Wang, Erjin Zhou,
  Haoqiang Fan, Xiangyu Zhang, and Gao Huang.
\newblock {MemoryVLA: Perceptual-Cognitive Memory in Vision-Language-Action
  Models for Robotic Manipulation}.
\newblock \emph{arXiv preprint arXiv:2508.19236}, 2025.
\newblock URL \url{https://arxiv.org/abs/2508.19236v2}.

\bibitem[Sim{\'e}oni et~al.(2025)Sim{\'e}oni, Vo, Seitzer, Baldassarre, Oquab,
  Jose, Khalidov, Szafraniec, Yi, Ramamonjisoa, Massa, Haziza, Wehrstedt, Wang,
  Darcet, Moutakanni, Sentana, Roberts, Vedaldi, Tolan, Brandt, Couprie,
  Mairal, J{\'e}gou, Labatut, and Bojanowski]{simeoni2025dinov3}
Oriane Sim{\'e}oni, Huy~V. Vo, Maximilian Seitzer, Federico Baldassarre, Maxime
  Oquab, Cijo Jose, Vasil Khalidov, Marc Szafraniec, Seungeun Yi, Micha{\"e}l
  Ramamonjisoa, Francisco Massa, Daniel Haziza, Luca Wehrstedt, Jianyuan Wang,
  Timoth{\'e}e Darcet, Th{\'e}o Moutakanni, Leonel Sentana, Claire Roberts,
  Andrea Vedaldi, Jamie Tolan, John Brandt, Camille Couprie, Julien Mairal,
  Herv{\'e} J{\'e}gou, Patrick Labatut, and Piotr Bojanowski.
\newblock {DINOv3}.
\newblock \emph{arXiv preprint arXiv:2508.10104}, 2025.
\newblock URL \url{https://arxiv.org/abs/2508.10104}.

\bibitem[{StarVLA Community}(2026)]{starvla2026}
{StarVLA Community}.
\newblock {StarVLA: A Lego-like Codebase for Vision-Language-Action Model
  Developing}.
\newblock \emph{arXiv preprint arXiv:2604.05014}, 2026.
\newblock URL \url{https://arxiv.org/abs/2604.05014v1}.

\bibitem[Torne et~al.(2026)Torne, Pertsch, Walke, Vedder, Nair, Ichter, Ren,
  Wang, Tang, Stachowicz, Dhabalia, Equi, Vuong, Springenberg, Levine, Finn,
  and Driess]{torne2026mem}
Marcel Torne, Karl Pertsch, Homer Walke, Kyle Vedder, Suraj Nair, Brian Ichter,
  Allen~Z. Ren, Haohuan Wang, Jiaming Tang, Kyle Stachowicz, Karan Dhabalia,
  Michael Equi, Quan Vuong, Jost~Tobias Springenberg, Sergey Levine, Chelsea
  Finn, and Danny Driess.
\newblock {MEM: Multi-Scale Embodied Memory for Vision Language Action Models}.
\newblock \emph{arXiv preprint arXiv:2603.03596}, 2026.
\newblock URL \url{https://arxiv.org/abs/2603.03596v2}.

\bibitem[Wang et~al.(2026{\natexlab{a}})Wang, Gu, Chen, Xu, Ma, Yang, Li,
  Huang, Wang, and Su]{dimwam2026}
Kai Wang, Zhaopeng Gu, Yixiang Chen, Yuan Xu, Qisen Ma, Jiabing Yang, Zhaowen
  Li, Yan Huang, Liang Wang, and Peng Su.
\newblock {DIM-WAM: World-Action Modeling with Diverse Historical Event
  Memory}.
\newblock \emph{arXiv preprint arXiv:2606.27677}, 2026{\natexlab{a}}.
\newblock URL \url{https://arxiv.org/abs/2606.27677v2}.

\bibitem[Wang et~al.(2026{\natexlab{b}})Wang, Huang, Li, Zhang, Liang, Jin,
  Chen, Chi, Zhou, Yu, Wang, Rui, Yao, Yuan, Shen, Zhu, Zhu, Gao, Chi, He,
  Zhang, Dong, Shao, and Zhao]{wang2026openwam}
Yuran Wang, Siqiao Huang, Mingleyang Li, Chenhao Zhang, Jiaqi Liang, Weiyang
  Jin, Yue Chen, Xuemin Chi, Donghao Zhou, Qize Yu, Yu-Kai Wang, Yuhan Rui,
  Shenzhe Yao, Zhen Yuan, Zhenhao Shen, Kefei Zhu, Zijie Zhu, Ning Gao, Xiaowei
  Chi, Guanqi He, Shanghang Zhang, Hao Dong, Lin Shao, and Hang Zhao.
\newblock {OpenWAM: An Open, Modular Exploration Towards Systematic
  World-Action Model Pretraining}.
\newblock \emph{arXiv preprint arXiv:2609.07398}, 2026{\natexlab{b}}.
\newblock URL \url{https://arxiv.org/abs/2609.07398v1}.

\bibitem[Yang et~al.(2026)Yang, Mu, Wei, Lu, Li, Xu, Xue, Yuan, Lin, Pang, and
  Xu]{yang2026memorywam}
Sizhe Yang, Juncheng Mu, Tianming Wei, Chenhao Lu, Xiaofan Li, Linning Xu,
  Zhengrong Xue, Zhecheng Yuan, Dahua Lin, Jiangmiao Pang, and Huazhe Xu.
\newblock {MemoryWAM: Efficient World Action Modeling with Persistent Memory}.
\newblock \emph{arXiv preprint arXiv:2606.20562}, 2026.
\newblock URL \url{https://arxiv.org/abs/2606.20562v1}.

\bibitem[Ye et~al.(2026)Ye, Ge, Zheng, Gao, Yu, Kurian, Indupuru, Tan, Zhu,
  Xiang, Malik, Lee, Liang, Ranawaka, Gu, Xu, Wang, Hu, Narayan, Bjorck, Wang,
  Kim, Niu, Zheng, Xie, Wu, Wang, Julian, Xu, Du, Chebotar, Reed, Kautz, Zhu,
  Fan, and Jang]{dreamzero2026}
Seonghyeon Ye, Yunhao Ge, Kaiyuan Zheng, Shenyuan Gao, Sihyun Yu, George
  Kurian, Suneel Indupuru, You~Liang Tan, Chuning Zhu, Jiannan Xiang, Ayaan
  Malik, Kyungmin Lee, William Liang, Nadun Ranawaka, Jiasheng Gu, Yinzhen Xu,
  Guanzhi Wang, Fengyuan Hu, Avnish Narayan, Johan Bjorck, Jing Wang, Gwanghyun
  Kim, Dantong Niu, Ruijie Zheng, Yuqi Xie, Jimmy Wu, Qi~Wang, Ryan Julian,
  Danfei Xu, Yilun Du, Yevgen Chebotar, Scott Reed, Jan Kautz, Yuke Zhu,
  Linxi~"Jim" Fan, and Joel Jang.
\newblock {World Action Models are Zero-shot Policies}.
\newblock \emph{arXiv preprint arXiv:2602.15922}, 2026.
\newblock URL \url{https://arxiv.org/abs/2602.15922v1}.

\bibitem[Yin et~al.(2026)Yin, Xu, Yang, Tam, Liu, Yao, Zeng, Cui, Wang, Yin,
  and Lin]{yin2026simplememvla}
Cheng Yin, Wang Xu, Junpeng Yang, Sikyuen Tam, Hanyu Liu, Yuan Yao, Xiangrui
  Zeng, Junbo Cui, Yequan Wang, Zhouping Yin, and Yankai Lin.
\newblock {SimpleMemVLA: A Simple but Effective Native-Video Memory for
  Vision-Language-Action Models}.
\newblock \emph{arXiv preprint arXiv:2609.05533}, 2026.
\newblock URL \url{https://arxiv.org/abs/2609.05533v2}.

\bibitem[Zhao et~al.(2026)Zhao, Xie, Zhao, Zhang, Wang, Wang, Liu, and
  Zhang]{zhao2026memory}
Sizhe Zhao, Haozhe Xie, Weiyu Zhao, Chenchu Zhang, Huan Wang, Chenyang Wang,
  Qinglin Liu, and Shengping Zhang.
\newblock {Memory as Plans: World-Action Modeling with Memory-Grounded
  Planning}.
\newblock \emph{arXiv preprint arXiv:2609.11561}, 2026.
\newblock URL \url{https://arxiv.org/abs/2609.11561v1}.

\bibitem[Zhou et~al.(2024)Zhou, Pan, LeCun, and Pinto]{zhou2024dinowm}
Gaoyue Zhou, Hengkai Pan, Yann LeCun, and Lerrel Pinto.
\newblock {DINO-WM: World Models on Pre-trained Visual Features enable
  Zero-shot Planning}.
\newblock \emph{arXiv preprint arXiv:2411.04983}, 2024.
\newblock URL \url{https://arxiv.org/abs/2411.04983v2}.

\end{thebibliography}

\clearpage
\appendix
\setcounter{equation}{0}
\renewcommand{\theequation}{A\arabic{equation}}
\renewcommand{\theHequation}{A.\arabic{equation}}
\section{Implementation details of \texorpdfstring{$\mathrm{R}^{3}$M-WAM}{R3M-WAM}}
\label{app:method_details}

This appendix specifies the inherited policy interfaces, the memory adapter, and the causal sequence-training implementation, distinguishing the original two-stage LaWAM pipeline from the single downstream memory-adaptation stage used by $\mathrm{R}^{3}$M-WAM.

\subsection{Inherited LaWAM policy interface}
\label{app:lawam_interface}

\begin{figure*}[tp]
    \centering
    \includegraphics[width=\textwidth]{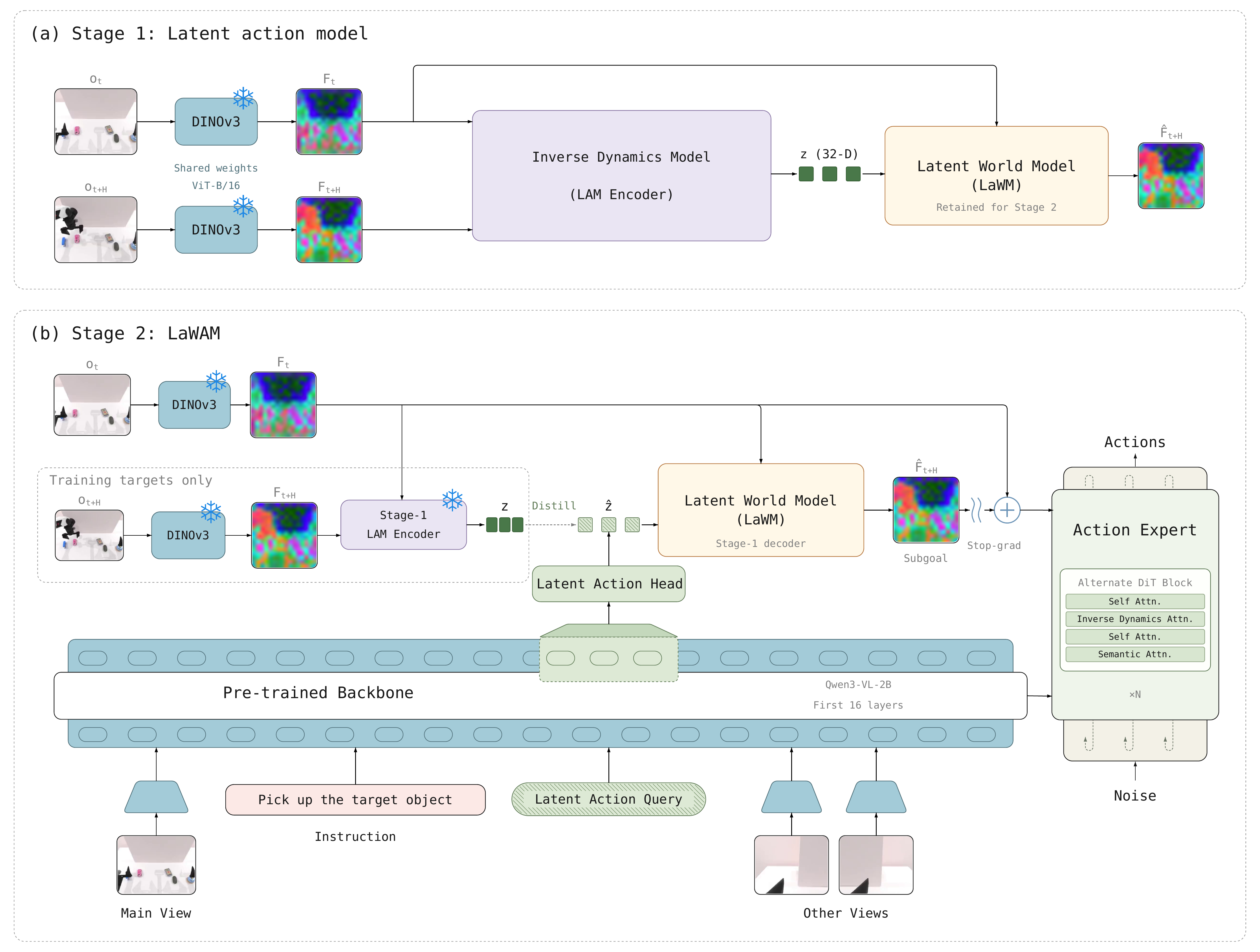}
    \caption{Original two-stage LaWAM architecture before memory adaptation.
    (a) Stage 1 applies the same frozen DINOv3 encoder independently to current and future observations; an inverse-dynamics model infers a continuous 32-dimensional latent action, and the LaWM decoder predicts future features from that latent and current features.
    (b) Stage 2 predicts a latent action from native latent-action query states, reuses LaWM to construct a visual subgoal, and samples action chunks with an Alternate-DiT expert.
    The frozen Stage-1 LAM provides posterior-mean distillation targets only during training; stop-gradient blocks action-loss gradients through the predicted future-feature condition.
    Blue snowflakes denote frozen modules. Photographs and input feature maps are real observations and their DINOv3 PCA visualizations; predicted output tiles are illustrations.
    Auxiliary heads and separate loss branches are omitted for clarity.
    The figure's $t+H$ denotes a schematic future observation; the chunk-end target offset is specified in Appendix~\ref{app:sequence_construction}.}
    \label{fig:lawam_two_stage}
\end{figure*}

\textbf{Stage 1: transition representation.}
Figure~\ref{fig:lawam_two_stage} summarizes the inherited LaWAM pipeline~\cite{chen2026lawam}.
A frozen DINOv3 encoder~\cite{simeoni2025dinov3} maps current and demonstrated future primary-view images independently into a shared patch-feature space.
The released LAM uses ViT-B/16 features from the penultimate Transformer block.
The two DINOv3 boxes show independent applications of the same frozen encoder.
An inverse-dynamics encoder infers a latent transition from the feature pair, and the forward decoder, retained as LaWM, reconstructs future features from current features and the latent.
The inverse-dynamics block includes a continuous 32-dimensional variational bottleneck: Stage-1 training uses reparameterized samples and KL regularization in addition to feature reconstruction.

\textbf{Stage 2: latent-conditioned policy.}
We implement the memory adapter within the LaWAM policy in StarVLA~\cite{starvla2026}.
The policy retains the first 16 Qwen3-VL language Transformer layers; prefix states $X_t$ and latent-action query states $C_t^Q$ are extracted after the last retained layer and final normalization.
The prompt places the primary-view image and instruction before eight native learnable latent-action query embeddings ($J=8$), followed by current auxiliary-view images and policy-conditioning tokens.
A single learned query in the inherited latent-action head cross-attends to the eight query-position states, followed by a residual feed-forward transformation and normalization, to predict one latent vector.
This head query, the eight query embeddings, and the memory reader's pooling query are distinct parameters.
The frozen Stage-1 LAM supplies a continuous 32-dimensional posterior-mean target from the demonstrated current/future feature pair.
Demonstrated future images supply training targets, while inference uses current observations and predicted future features.

\textbf{Inherited prediction and conditioning paths.}
LaWM decodes the predicted latent action with current DINOv3 features to obtain predicted future features in the same space.
The Alternate-DiT action expert receives backbone hidden states together with current and predicted future DINOv3 features.
DINOv3 is separate from the Qwen3-VL vision encoder that processes policy observations.
During memory adaptation, DINOv3 and the posterior teacher remain frozen, while the inherited future-feature decoder is trainable.
Our adapter extends this native interface with recurrence and temporally enriched primary-view features while preserving its language-side image-token and query counts.

The action expert retains conditional flow matching~\cite{lipman2022flow}.
For a demonstrated action chunk $A$, Gaussian noise $\epsilon$, and flow time $\tau$,
\begin{equation}
\begin{aligned}
    A^\tau &= (1-\tau)\epsilon+\tau A, \\
    u^\tau &= A-\epsilon, \\
    \mathcal{L}_{\mathrm{act}}
        &= \mathbb{E}\!\left[
        \|v_\eta(A^\tau,\tau;\mathcal{C})-u^\tau\|^2\right],
\end{aligned}
\label{eq:app_action_flow}
\end{equation}
where the squared error is averaged over valid action entries and $\mathcal{C}$ includes the backbone hidden states, current DINOv3 features, and predicted future features.
Conditioning features are constructed once per action chunk, reused across training-time noise samples, and held fixed throughout inference-time action denoising.
The recurrent state advances once at this chunk boundary.
With scheduled sampling disabled, training conditions on predicted future features, matching inference.
In the reported recipes, action-loss gradients stop at the predicted future-feature condition. The action loss still trains the backbone and action expert. The separate memory gradient routing determines whether it updates the reader, core, and writer.

\subsection{Reader, recurrent state, and residual writer}
\label{app:memory_modules}

The evaluated cores use a 2048-dimensional reader and writer interface with one learned attention-pooling query.
For the prefix states $X_t$, the reader applies layer normalization, learned key/value projections, masked attention pooling, a fusion projection, and output normalization, using only valid tokens preceding the latent-action query block.
With normalized states $\overline{X}_t$, learned query $\rho$, keys $K_t$, and values $V_t$,
\begin{equation}
\begin{aligned}
    K_t &= \overline{X}_t W_K,\qquad
    V_t = \overline{X}_t W_V, \\
    p_t &= \operatorname{softmax}\!\left(
      \frac{\rho K_t^{\mathsf{T}}}{\sqrt{d_r}}\right)V_t, \\
    r_t &= \operatorname{LN}_{o}(W_f p_t^{\mathsf{T}}),
\end{aligned}
\label{eq:app_reader}
\end{equation}
with invalid source positions masked before softmax.
Here $\rho$ is a row-vector pooling query and $W_f$ is the fusion projection; batch dimensions are suppressed.
This readout instantiates $R_\psi$ in Eq.~(\rmvlamainref{eq:memory_update}{1}) of the main paper.

The GRU has a learned initial state initialized to zero, PyTorch-default recurrent initialization, and no additional gate normalization in the default configuration~\cite{chung2014empirical}.
At a decision boundary, the preceding state $m_{t-1}$ supplies the current query residual, while the current prefix readout updates the state for the next decision.
Current observations still affect the current action through the backbone's direct pathway.
The state resets to its learned initialization at episode boundaries and updates once per action chunk.
The Mamba2 state and core selection are described in Appendix~\ref{app:core_selection}.

The residual writer is a bias-free two-layer MLP with dimensions $2048\rightarrow2048\rightarrow(8\times2048)$ and a SiLU activation between the layers.
Only the second linear layer is zero-initialized.
The residual is reshaped to eight query slots and added to the native query embeddings, preserving the prompt length.
Zero-initializing the output projection preserves the native query embeddings at initialization and initially blocks task-loss gradients to earlier writer/core/reader parameters through this branch; those paths open as the output projection learns.

\subsection{Fine-grained visual history}
\label{app:visual_history}

Following the factorized multi-frame design of MEM~\cite{torne2026mem}, the Qwen3-VL vision encoder for the primary view processes an eight-frame causal history with stride four in the $H=32$ configuration.
The window contains the current frame and offsets $-4,-8,\ldots,-28$; auxiliary cameras provide current frames only.
These offsets are measured in observation-sampling intervals on the aligned observation--action sampling grid.
Temporal encoding consumes relative times on this grid.
Training records can provide observation timestamps; the RMBench policy constructs relative times from observation-step differences divided by the configured FPS.
Streams with different update rates require alignment before constructing a shared history window.
Unavailable pre-episode frames may be filled for tensor construction and are marked invalid in the temporal-attention mask.

The Qwen3-VL vision implementation modifies blocks with zero-based indices $3,7,11,15,19,23$.
For each spatial patch location, causal temporal attention mixes value features across the camera's history; spatial attention then processes each frame using the pretrained attention projections.
The temporal encoding uses sine and cosine-minus-one components, so the encoding at relative time zero is zero.
For a single valid current frame, the temporal mixing reduces to the original value features.
The modification introduces no new visual projection parameters.

Only current-frame features are passed to the language backbone through Qwen3-VL's final visual merger and intermediate DeepStack interfaces.
The number of language-side image tokens therefore matches the corresponding current-image prompt.
The temporally enriched current-frame features support current action prediction and supply frame-level historical detail to the chunk-level memory update.
Processing the additional frames incurs extra visual-encoding computation despite the unchanged language-side token count.

\subsection{Sequence construction and valid supervision}
\label{app:sequence_construction}

Let $L$ be the number of temporally aligned observation--action records in an episode, measured at the dataset recording cadence, and let $H$ denote the effective action-chunk length.
For phase $p$, decision anchors are $n_k=p+kH<L$.
The implementation uses the phase set $\{0,\ldots,\min(H,L)-1\}$ and advances anchors by $H$.
The length-dependent bound handles short episodes while preserving the nominal phase set $\{0,\ldots,H-1\}$ for $L\geq H$.
The dataset represents these episode/phase pairs as virtual indices and uses the existing mixture sampler.
A configurable start limit $U$ changes the phase set to $\{0,\ldots,\min(U,L)-1\}$ independently of the stride $H$.
For $L\geq H$, choosing $U<H$ preserves earlier anchors at the cost of full phase coverage.
Each phase-shifted sample initializes its recurrent state at the first sampled anchor.

Each anchor retains the contiguous action entries from its start, with at most $H$ valid steps.
The last chunk contains $\min(H,L-n_k)$ valid action steps, and padded steps/dimensions are excluded from the action mean.
In the RMBench adaptation, both future-feature supervision and the latent-action teacher use the primary-view observations at indices $n_k$ and $n_k+H-1$ when the latter is available.
For a 32-action chunk, the demonstrated future target is therefore at $n_k+31$, whereas the next decision anchor is $n_{k+1}=n_k+32$.
The default tail policy disables auxiliary supervision when that future target lies outside the episode.
The tail-supervision variant used in the supervision ablation clamps the future target to the same episode's final observation, as described in Appendix~\ref{app:supervision_routing}.

The task-specific RMBench runs use 20- or 32-action chunks, and the jointly trained RMBench run uses 20-action chunks.
The generic model template retains an action capacity of 50 samples; effective valid length is determined by the dataset recording cadence and chunk duration.
The main predictive weights are $\lambda_z=\lambda_v=0.1$ in this configuration.
No subtask-boundary weighting or additional semantic labels are used by the current sequence trainer.

\subsection{Parallel computation, gradients, and optimization}
\label{app:parallel_training}

Language-backbone attention remains confined to each decision's token sequence.
Both prefix and suffix traverse the same shared text layers with their original per-sample position indices.
At each layer, the suffix receives its own prefix keys and values, reproducing the causal token dependencies of an unsplit forward pass.
Prefix cache tensors retain the gradients required by the downstream suffix computation.
Visual encoding for primary and auxiliary views can be batched before this split; only the text-side auxiliary-view suffix depends on the memory-conditioned query computation.

The parallel path relies on a state-independent hidden-state reader on the prefix preceding the latent-action query block and residual injection confined to those queries.
Both reported RMBench configurations use a BPTT window of 77 action chunks.
For longer episodes, the trainer backpropagates per BPTT window, carries state values to the next window, and detaches them at the window boundary.
Gradients are accumulated before the optimizer update.

Reader-to-backbone gradients are separately configurable.
The reported experiments enable reader-input gradients (Appendix~\ref{app:training_configuration}).
When the reader input is detached, reader, core, and writer parameters remain trainable through later prediction losses.
The backbone still receives its direct policy losses.
Enabling the reader-input gradient adds a cross-time backbone path while preserving the forward computation.
This switch is separate from detaching recurrent states at BPTT boundaries and selecting which losses update memory parameters (Appendix~\ref{app:supervision_routing}).

The implementation uses non-reentrant activation checkpointing in the text layers and visual encoder to reduce saved activations.
Action and auxiliary losses are normalized by their respective valid element/sample counts over the accumulated episodes and training ranks.

\section{Recurrent core and selection}
\label{app:core_selection}

The shared reader produces a 2048-dimensional input to a single causal Mamba2 block~\cite{dao2024transformers} with state dimension 64, expansion factor two, convolution width four, head dimension 64, and one group. The block carries a causal-convolution history and a state-space cache. Its previous output is stored as the readout consumed by the writer. Episode resets initialize both caches to zero and restore the learned initial readout. Between BPTT windows, the model carries these values forward with their gradients detached.

In exploratory experiments, GRU converged faster and achieved higher, more consistent success rates in single-task training. Mamba2 showed smaller drops in success relative to single-task training when trained jointly. Based on these observations, we use GRU for task-specific experiments, including real-robot evaluation, and Mamba2 for joint training.

One possible explanation is that the Mamba2 input projection produces separate signals for the expanded sequence features, state writes and reads, discretization step, and output gate. The input to this projection encodes the task instruction and visual context. The resulting selective updates can, in principle, vary which history the shared core retains or exposes for different tasks. The experiment compares complete cores, so the contribution of this mechanism remains a hypothesis.

\section{Additional experimental details}
\label{app:experiment_details}

We provide additional training settings, clarify the memory-supervision and component controls, and describe the real-world training and deployment protocols.

\subsection{Training configuration and evaluation protocol}
\label{app:training_configuration}

The principal training settings are given in Table~\rmvlamainref{tab:experiment_settings}{1} of the main paper.
The main RMBench runs initialize from the released LaWAM RoboTwin fine-tuned model, with a newly initialized memory branch and optimizer.
They use a training seed of 2026 and sample from all 50 public demonstrations for each task.
The task-specific GRU runs use an action-chunk length of 20 or 32 depending on the task. For example, Press Button uses 20 and Swap Blocks uses 32. The joint Mamba2 run uses 20 for all tasks. With a chunk length $H$, phases range from $0$ to $H-1$, and decision anchors advance by $H$ samples. Both recipes mask incomplete tail actions and auxiliary targets. The primary camera history is sampled at stride four, with offsets $-28,-24,\ldots,0$ for GRU and $-16,-12,\ldots,0$ for the joint Mamba2 run. Simulation observations and actions use the configured 17\,Hz cadence. Real-world recording and action delivery use 30\,Hz. Temporal encoding uses relative observation times on the sampling grid.

The additional AdamW settings are $(\beta_1,\beta_2)=(0.9,0.95)$, $\epsilon=10^{-8}$, and weight decay $10^{-8}$, with a gradient-clipping norm of 1.0.
Training uses BF16. The joint policy accumulates nine sequences per GPU per update and uses normalization computed across all nine tasks. We use a 1,000-update warmup for joint training and retain the same peak learning rates as in task-specific training.
Cosine decay preserves the relative learning-rate scale of each parameter group, giving a minimum future-feature decoder rate of $1.5\times10^{-6}$.
Reader-input gradients are enabled for the memory-adapted runs.

The language backbone retains its first 16 Transformer layers.
Token embeddings remain frozen, while the retained language layers, vision encoder, and merger are trainable.
The latent-action posterior teacher and DINOv3 encoder remain frozen; the inherited future-feature decoder is trainable.
The predicted future features remain action conditions, with action-loss gradients through that feature condition detached.
Action loss trains the backbone through the memory-conditioned states. In the joint Mamba2 recipe, the memory parameters themselves receive only the latent-action and future-feature gradients.

The $\pi_{0.5}$ and Mem-0 scores are quoted from RMBench~\cite{chen2026rmbench}. The LingBot-VA and DiM-WAM scores are taken from the same evaluation table in DiM-WAM~\cite{dimwam2026}, which uses head and front camera views, a 30-frame window, and $128\times128$ inputs. The two methods there use 50 demonstrations, 1,500 training steps, and 100 evaluation rollouts per task.
OpenWAM~\cite{wang2026openwam} is trained and evaluated by us on all nine RMBench tasks.
Each task uses its fixed benchmark instruction consistently during training and inference.
Our evaluations use 100 rollouts per task with the same fixed task-specific environment seeds, ten action-denoising steps, and full execution of each chunk before the next inference and memory update.
Memory is reset at episode boundaries.
Quoted literature scores retain their original evaluation protocols.
The episode-initial group comprises Observe and Pick Up, Rearrange Blocks, Put Back Block, Swap Blocks, and Swap T; the accumulated-history group comprises Battery Try, Blocks Ranking Try, Cover Blocks, and Press Button.
Group means use five and four tasks, respectively, whereas the overall mean uses all nine tasks.

\subsection{Selective gradients to memory parameters}
\label{app:supervision_routing}

The supervision ablation changes gradient routing to memory parameters only.
The full-control memory objective contains action, latent-action, and future-feature losses; the action-only variant retains only action gradients to memory, and the prediction-only variant retains both predictive gradients.
The no-future-feature variant retains action and latent-action gradients.
The weights on retained predictive terms remain 0.1, while non-memory parameters are trained with the complete objective in all variants.
Predictive supervision of the backbone and prediction heads is preserved in every variant.
The reader-input gradient switch and state detachment at BPTT boundaries are separate controls from this routing.

All four variants use the same initialization, demonstrations, training hyperparameters, and task-specific evaluation seeds, differing only in the losses that update memory.
The supervision ablation uses 10,000 optimizer updates, retaining the same 100-update warmup followed by 9,900 cosine-decay updates; evaluation uses the final checkpoint.
Unavailable future targets are clamped to the final observation of the same episode instead of masked as in the main runs, while the action-validity mask is unchanged.
The routing implementation obtains selected-objective memory gradients and full-objective non-memory gradients on the same batch, then applies one optimizer and scheduler update.
Gradient clipping is applied jointly after routing, so its common scale can depend on the selected memory gradients.

The corresponding task-success results are reported in Table~\rmvlamainref{tab:memory_supervision}{3} of the main paper.

\subsection{Component controls and optimization diagnostics}
\label{app:optimization_diagnostics}

Component controls distinguish the recurrent state from multi-frame visual history.
An isolated recurrence-disabled control retains the temporal visual encoder and the episode-sequence training protocol; an isolated visual-history-disabled control retains the reader, GRU, writer, and sequence protocol.
The variant with neither component uses single-frame visual processing without the recurrent branch.
All four controls use the same initialization, loss weights, action horizon, sampling, update budget, target-validity rules, and evaluation protocol; only the presence of the two history components changes.
The Press Button results for these four configurations are reported in Table~\rmvlamainref{tab:history_components}{4} of the main paper.

We also explored memory adaptation on OpenWAM and joint versus alternating memory/policy optimization during early development.
Those trials used evolving implementations and serve as exploratory development context.
The reported LaWAM-based memory adaptation uses joint optimization.

\subsection{Parameter accounting and inference timing}
\label{app:efficiency_accounting}

The default reader uses three bias-free $2048\times2048$ projections, two layer normalizations, and one learned pooling query.
The GRU includes its reset, update, and candidate parameters and a learned initial state.
The writer uses bias-free $2048\rightarrow2048\rightarrow8\times2048$ projections.
Counting parameters in the instantiated memory module gives 75,522,048 additional parameters (Table~\ref{tab:memory_parameter_counts}).
The factorized temporal visual modification reuses pretrained projections and adds no new visual projection parameters, although processing historical frames adds computation.
The accounting covers the GRU adapter described in Appendix~\ref{app:memory_modules}.

\begin{table}[t]
    \caption{Additional parameters in the evaluated GRU memory adapter, counted from the module implementation. Values are reported in millions (M), rounded to one decimal place.}
    \label{tab:memory_parameter_counts}
    \centering
    \small
    \begin{tabular}{@{}lr@{}}
        \toprule
        Component & Parameters \\
        \midrule
        Attention-pooling reader & 12.6M \\
        GRU and learned initial state & 25.2M \\
        Residual query writer & 37.7M \\
        \midrule
        Total added & 75.5M \\
        \bottomrule
    \end{tabular}
\end{table}

The latency comparison uses 500 complete policy inference calls per model on an RTX 5090 with ten action-denoising steps, after three warmup calls without robot commands.
Table~\ref{tab:deployment_accounting} gives the mean and variance for each model; the corresponding standard deviations are 1.35\,ms for LaWAM and 1.61\,ms for $\mathrm{R}^{3}$M-WAM.
The timing includes the model's visual encoding, memory computation, transition prediction, and action sampling, but excludes camera acquisition, communication, and execution of the action chunk.
At a 30\,Hz action-delivery rate, each policy inference supplies a 32-action chunk, and the next inference follows execution of that chunk.
The comparison measures the complete adaptation, including historical visual encoding and the recurrent adapter.

\begin{table}[t]
    \caption{Complete-policy inference latency on RTX 5090: 500 measured calls per model, ten denoising steps, and three warmup calls. Variance is in squared milliseconds. The measurement excludes camera acquisition, communication, and action execution.}
    \label{tab:deployment_accounting}
    \centering
    \small
    \setlength{\tabcolsep}{3pt}
    \begin{tabular}{@{}lrr@{}}
        \toprule
        Policy & \shortstack{Mean latency\\(ms)} & \shortstack{Latency variance\\(ms$^2$)} \\
        \midrule
        LaWAM & 87.58 & 1.81 \\
        $\mathrm{R}^{3}$M-WAM & 107.60 & 2.59 \\
        \bottomrule
    \end{tabular}
\end{table}

\subsection{Real-world task reporting}
\label{app:real_world_protocol}

The real-world task uses an AGIBot G2 robot with a head camera and two wrist cameras.
The tissue-extraction instruction specifies the target number of tissues.
The relevant history is the progress of previous successful extractions, which determines whether the next decision should continue extracting or terminate and return to rest.
Observations are recorded at 30\,Hz; deployment delivers actions at 30\,Hz and executes all 32 actions before the next policy decision.
Both policies use the same 143 demonstrations and pretrained LaWAM initialization described in the main paper, and are trained for 20k optimizer updates.
The no-memory baseline follows the original LaWAM implementation and its native chunk sampling, with a batch size of 32 per GPU and 256 across eight GPUs.
The memory-adapted policy uses one episode-sequence sample per GPU, eight globally, with the default memory-training settings: GRU2048, eight-frame/stride-four primary-view history, and a 77-chunk BPTT window.
Both use the default AdamW and learning-rate settings summarized above.
The memory trainer holds out validation data by trajectory using a 10\% tail split in dataset order.
The two training procedures share an optimizer-update budget while consuming different units of sampled data: action chunks for the baseline and episode sequences for the memory-adapted policy.

Each policy is evaluated over 56 trials, with task-completion results reported in Table~\rmvlamainref{tab:real_world_results}{5} of the main paper.

\end{document}